\documentclass[conference]{IEEEtran}
\IEEEoverridecommandlockouts

\usepackage{cite}
\usepackage{amsmath,amssymb,amsfonts}
\usepackage{graphicx}
\usepackage{textcomp}
\usepackage{xcolor}
\usepackage{dblfloatfix}
\usepackage{flushend}
\def\BibTeX{{\rm B\kern-.05em{\sc i\kern-.025em b}\kern-.08em
    T\kern-.1667em\lower.7ex\hbox{E}\kern-.125emX}}
\begin{document}

\title{CSG-BERT: A Contrastive Signed Graph Diffusion Network with DNABERT Sequence Embeddings for Predicting Crop Gene-Phenotype Associations
}

\author{\IEEEauthorblockN{Xin Yang}
\IEEEauthorblockA{\textit{College of Computer and Information Science}\\
Southwest University\\
Chongqing, China\\
xyang2025@email.swu.edu.cn}
\and
\IEEEauthorblockN{Ye Yuan\textsuperscript{*}\thanks{\textsuperscript{*}Corresponding author: Ye Yuan (yuanyekl@swu.edu.cn).}}
\IEEEauthorblockA{\textit{College of Computer and Information Science}\\
Southwest University\\
Chongqing, China\\
yuanyekl@swu.edu.cn}
}

\maketitle

\begin{abstract}
Predicting gene--phenotype association direction can prioritize candidates for crop improvement. We present CSG-BERT, a framework that integrates DNA sequence representations with contrastive learning on signed graphs. Its feature branch uses frozen DNABERT-2 embeddings to encode sequence information, while its contrastive design combines a nonlinear inter-view projection head with a sign-aware objective. Signed diffusion and stochastic edge removal generate complementary graph views, and separate positive and negative encoders preserve association direction. The classifier learns from signed observations and sampled unobserved pairs. Evaluation on held-out signed pairs reports AUC and binary, micro-, and macro-F1. The reported CSG-BERT configurations achieve AUC values of 0.8035 on cotton and 0.6973 on rapeseed. Configuration comparisons describe the recorded results of sequence-feature and projection-head variants.

\end{abstract}

\begin{IEEEkeywords}
contrastive learning, DNA language model, gene-phenotype association, graph diffusion, signed graph neural network.
\end{IEEEkeywords}

\section{Introduction}
Predicting gene--phenotype association signs helps prioritize crop candidates. TWAS links predicted expression with traits \cite{b3}, but its statistical direction alone does not establish causality. Sequence and network integration has also been studied for protein-interaction prediction \cite{team66}, motivating complementary biological inputs. Signed GNNs distinguish positive and negative relationships \cite{b5,b6}; CSGDN combines signed diffusion with graph augmentation and contrastive learning for crop associations \cite{csgdn}.

We propose CSG-BERT as a framework for association-sign prediction that couples sequence-based node features with multi-view signed-graph learning. The feature design uses frozen 768-dimensional DNABERT-2 representations \cite{b17} to provide gene sequence information. The contrastive design places a nonlinear projection head in the inter-view branch, following projection-based learning \cite{b20}, and combines view alignment with sign-aware learning on the encoder outputs. This separation gives contrastive alignment its own representation space while preserving the encoder features for prediction.

The framework integrates these two design choices with signed diffusion, sign-specific graph encoders, and a three-output classifier. Experiments report performance on cotton and rapeseed, and compare the recorded feature and projection-head configurations. The prediction target is the direction of a statistical gene--phenotype association.

\section{Related Work}
\subsection{Biological and Sparse Association Learning}
SGNNMD predicts signed miRNA--disease relationships \cite{b6}; sequence--network integration, multisource metapaths, and multiview fusion support protein-interaction, miRNA--drug, and protein-complex prediction \cite{team66,luo1,luo2}. Sparse interaction modeling includes efficient nonnegative factors, randomized layers, prediction sampling, and neural latent features \cite{team69,team19,team55,luo12}. Adaptive divergences, multiple metrics, and nonnegative autoencoders address heterogeneous incomplete observations \cite{team12,team18,team22,team48,team51}. Robust autoencoders and low-rank recovery handle corruption \cite{team29,team32}; nonlinear CP, neural Tucker, auto-encoding Tucker, and aspect-wise attention model multimode interactions \cite{team67,team33,luo7,luo8,luo19}. Adaptive ADMM and accelerated biased factors refine sparse matrix learning \cite{team42,luo18}. Density-aware regularization and bias-extended tensors address uneven observations \cite{team38,luo21}.

Optimization studies use PI/PID feedback, fuzzy control, and error refinement \cite{team9,team15,team11,team7}, or particle-swarm adaptation \cite{team14,team16,team20}. Fast-converging factors, parallel SGD, and parallel-optimization surveys address efficiency \cite{team23,team49,team52,luo15}; preprocessing-bias analysis and feature-weighted fuzzy clustering examine representation choices \cite{team27,team100}. Tensor compression and streaming feature selection address efficiency \cite{luo11,luo13,luo14}. These methods do not supply biological sign labels.

\subsection{Graph Structure and Dynamics}
Graph-incorporated factors, two-stream models, node collaboration, and convolution pooling combine attributes with connectivity \cite{team70,team74,team8,luo3}. Modularized aggregation, $k$-hop neighborhoods, PageRank dual channels, and neighborhood resonance provide other structural mechanisms \cite{luo4,team5,luo5,luo6}. Symmetry-preserving streams, ADMM factors, and second-order factorization address undirected graphs \cite{team13,team68,team86}. Community methods use symmetric factorization, graph regularization, and high-order proximity \cite{team94,team54,team76}; constrained embedding, fuzzy clustering, and attributed Bayesian clustering provide alternatives \cite{team97,team98,team101,luo20}.

Dynamic-network factorization and surveys distinguish static and evolving interactions \cite{team92,team85,team83}. Time-frequency convolutions, global--local self-supervision, and tensor attention extend temporal graph learning \cite{team3,team6,team10}. Graph-tensor convolutions, graph mixers, and graph-informed tensor factors model spatiotemporal dependence \cite{team4,luo9,luo10}; Kalman factors, causal tensor convolutions, and temporally constrained completion address temporal structure \cite{team17,luo16,luo17,luo22}. Visibility attention, similarity-based visibility graphs, and complex-network forecasts also connect sequence information with graph structure \cite{cv1,cv2,cv3,cv4,cv5}. These temporal studies contextualize extensions; our static task uses signed diffusion and contrastive learning \cite{csgdn,b13}.

\subsection{Sequence Representations and Complementary Evidence}
DNABERT-2 provides transferable multispecies sequence representations \cite{b17}. Broader sensing research studies low-rank synchronization, sparse-trajectory prediction, cross-modal fusion, visual pose estimation, and label-efficient active learning \cite{ext1,ext2,ext3,ext4,ext5}. These studies motivate structural priors and complementary inputs without establishing crop prediction performance. Our frozen gene embeddings complement the graph; projection only serves inter-view alignment.

\section{Materials and Datasets}

\subsection{Benchmark Descriptions}
We use the cotton and rapeseed gene--phenotype benchmarks \cite{csgdn}. The upstream pipeline normalizes phenotypes with R's \texttt{qqnorm}, estimates population structure with TASSEL PCA, performs linear-mixed-model GWAS with FaST-LMM, and obtains expression--trait association scores with FUSION TWAS. Graph learning uses the resulting candidate lists.

\emph{Upland cotton (\textit{Gossypium hirsutum}).} The cotton benchmark uses the identifier \texttt{4DPA} and four fiber-quality traits: fiber length (FL), fiber strength (FS), fiber elongation rate (FE), and fiber uniformity (FU). The phenotype and transcriptome source is the cotton fiber-development study \cite{b8}; the reference genome follows Wang \emph{et al.} \cite{wangcotton}. The benchmark description reports 523, 1129, 1521, and 509 TWAS association records for FL, FS, FE, and FU, respectively. These are source-catalog counts before construction of the learning splits. The reused catalog pools developmental-stage records under this benchmark identifier.

\emph{Rapeseed (\textit{Brassica napus}).} The seed oil content (SOC) benchmark \cite{b9} represents the 20- and 40-DPA stages as two phenotype nodes. It uses the \textit{B. napus} v4.1 reference genome, with 605 gene--SOC association records at 20 DPA and 148 at 40 DPA. SOC is one trait measured at two developmental stages.

\subsection{Association Labels and Candidate Selection}
The three labels are positive, negative, and neutral, using signed observations and sampled unobserved pairs \cite{csgdn}. Positive and negative denote statistical association direction. Neutral denotes a sampled pair without an observed signed association, rather than a confirmed biological non-association; such samples can include false negatives.

The retained candidate records have FDR below $0.05$; graph learning applies no additional significance test. Cotton labels use TWAS z-score signs, and rapeseed labels use the supplied regression-effect signs. Repeated gene--trait keys retain the first supplied record. Section~\ref{sec:setup} gives the class counts and neutral-sampling rule.

\subsection{Sequence Features}
The sequence-feature branch uses frozen DNABERT-2-117M representations of width 768 \cite{b17}. Coding DNA is byte-pair tokenized into chunks of at most 510 ordinary tokens plus two special tokens. The sequence extraction procedure averages final hidden states within each chunk and then across chunks. The supplied cotton gene-feature matrix also has width 768. Phenotype rows are zero-filled, and gene and phenotype rows pass through a shared learned input projection. BLAST similarity profiles \cite{b18} provide the sequence-similarity feature configuration used in the comparisons.

\section{Preliminaries}
Let $\mathcal{V}=\{v_1,\ldots,v_N\}$ and $\mathcal{P}=\{p_1,\ldots,p_M\}$ denote genes and phenotypes, and let $\mathcal{U}=\mathcal{V}\cup\mathcal{P}$. The observed training graph is bipartite, $\mathcal{G}=(\mathcal{U},\mathcal{E}^+\cup\mathcal{E}^-)$, with positive and negative statistical associations as its two edge types. Its symmetric adjacency $\mathbf A$ has entries in $\{-1,0,+1\}$. An adjacency zero records a missing training edge; it does not certify non-association. Sampled neutral pairs enter the classifier loss and are not added as signed graph edges. For a candidate pair $(v,p)$, learned embeddings $\mathbf z_v,\mathbf z_p\in\mathbb R^d$ support three-output classification during training and binary sign evaluation on held-out signed pairs. Table~\ref{tab:notation} summarizes the main notation.

\begin{table}[!b]
\caption{Main Notations Used Throughout This Paper}
\label{tab:notation}
\centering
\renewcommand{\arraystretch}{1.0}
\begin{tabular}{c l}
\hline
\textbf{Notation} & \textbf{Description} \\
\hline
$\mathcal{G}$ & Signed bipartite graph of genes and phenotypes \\
$\mathcal{V}, \mathcal{P}$ & Sets of gene nodes and phenotype nodes \\
$\mathcal{E}^{+}, \mathcal{E}^{-}$ & Sets of positive and negative edges \\
$\mathbf{A}$ & Signed adjacency matrix \\
$\mathbf{X}$ & Node feature matrix (DNABERT-2 embeddings) \\
$\mathbf{P}, \mathbf{P}^{+}, \mathbf{P}^{-}$ & Transition matrix and its positive/negative parts \\
$\mathbf{S}$ & Diffused signed adjacency matrix \\
$\mathcal{G}_{k}$ & The $k$-th augmented graph view \\
$\mathbf{z}_{i}^{k,\sigma}$ & Embedding of node $i$ in view $k$ of sign $\sigma$ \\
$\mathbf{q}_{i}^{k,\sigma}$ & Projected representation for contrastive learning \\
$\mathcal{L}_{\mathrm{inter}}, \mathcal{L}_{\mathrm{intra}}$ & Inter-view and sign-aware contrastive losses \\
$\mathcal{L}_{\mathrm{cls}}$ & Link-sign classification loss \\
\hline
\end{tabular}
\end{table}

\section{Proposed Method}

\subsection{Overview}
\begin{figure*}[!t]
\centering
\includegraphics[width=\textwidth]{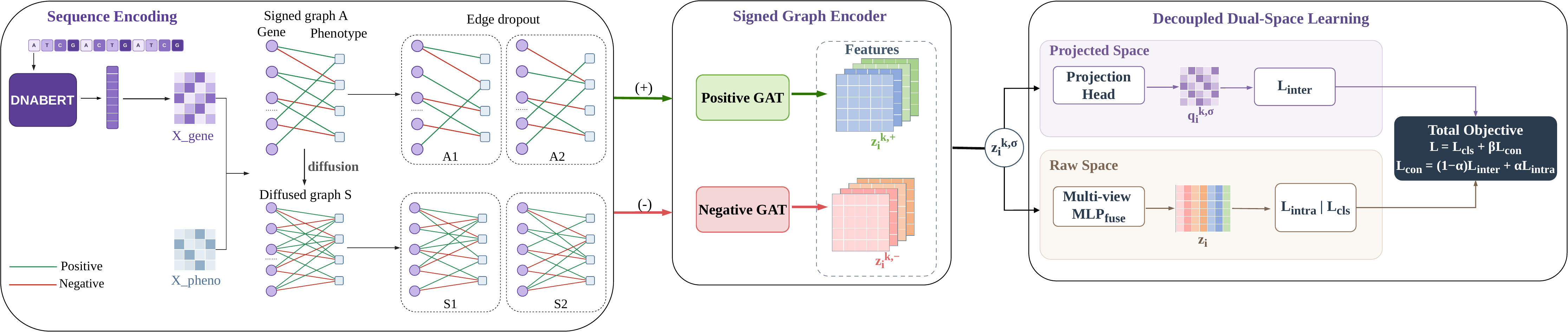}
\caption{Overall architecture of the proposed CSG-BERT model.}
\label{fig:arch}
\end{figure*}

CSG-BERT contains a sequence-feature branch, signed diffusion, stochastic view generation, sign-specific encoders, and a joint classification and contrastive objective. Signed diffusion and multi-view learning build on established graph-learning methods \cite{csgdn,b13}. The sequence branch maps gene representations into the graph encoder's input space. The contrastive branch projects each view for inter-view alignment, while sign-aware learning and classification use unprojected encoder representations. Fig.~\ref{fig:arch} summarizes the data flow. The observed graph is bipartite; the auxiliary diffusion graph can also connect nodes of the same type.

\newcommand{\resulttables}{%
\begin{table*}[!t]
\caption{Link-Sign Prediction Results (Mean $\pm$ Standard Deviation); Best Values Are in Bold}
\label{tab:results}
\centering
\footnotesize
\renewcommand{\arraystretch}{0.90}
\begin{tabular}{l c c c c c}
\hline
Metric & SGCN & SGCL & SGNNMD & CSGDN & CSG-BERT \\
\hline
\multicolumn{6}{l}{\emph{Upland cotton (\textit{G. hirsutum})}} \\
AUC & 0.7682$\pm$0.0185 & 0.7620$\pm$0.0120 & 0.7308$\pm$0.0155 & 0.7814$\pm$0.0115 & \textbf{0.8035$\pm$0.0202} \\
Binary-F1 & 0.6800$\pm$0.0138 & 0.6786$\pm$0.0211 & 0.7476$\pm$0.0237 & 0.7833$\pm$0.0120 & \textbf{0.7959$\pm$0.0346} \\
Micro-F1 & 0.7666$\pm$0.0191 & 0.7819$\pm$0.0111 & 0.7615$\pm$0.0156 & 0.7951$\pm$0.0217 & \textbf{0.8037$\pm$0.0192} \\
Macro-F1 & 0.7653$\pm$0.0198 & 0.7814$\pm$0.0113 & 0.7097$\pm$0.0161 & 0.7786$\pm$0.0118 & \textbf{0.8021$\pm$0.0209} \\
\hline
\multicolumn{6}{l}{\emph{Rapeseed (\textit{B. napus})}} \\
AUC & 0.6367$\pm$0.0304 & 0.6488$\pm$0.1063 & 0.6397$\pm$0.0605 & 0.6569$\pm$0.0289 & \textbf{0.6973$\pm$0.0866} \\
Binary-F1 & 0.8465$\pm$0.0740 & 0.5755$\pm$0.0119 & 0.6394$\pm$0.0884 & 0.8340$\pm$0.0455 & \textbf{0.8774$\pm$0.0306} \\
Micro-F1 & 0.7656$\pm$0.0819 & 0.5530$\pm$0.0249 & 0.7576$\pm$0.1009 & 0.7470$\pm$0.0543 & \textbf{0.8040$\pm$0.0484} \\
Macro-F1 & 0.6227$\pm$0.0323 & 0.5625$\pm$0.0938 & 0.6268$\pm$0.0706 & 0.6321$\pm$0.0223 & \textbf{0.6896$\pm$0.0799} \\
\hline
\end{tabular}
\end{table*}
}

\subsection{Signed Graph Diffusion}
Signed random walk with restart (SRWR) \cite{srwr} extends observed association information through the training graph. The graph is formed after splitting the observed pairs. Validation and test labels are not used to construct the adjacency or diffusion scores; inferred diffusion edges may nevertheless coincide with a held-out pair.

Set $D_{ii}=\sum_j|A_{ij}|$ and $\mathbf P=\mathbf D^\dagger\mathbf A$, where $D^\dagger_{ii}=1/D_{ii}$ for nonzero degree and $0$ otherwise. Write $\mathbf P=\mathbf P^+-\mathbf P^-$ with both parts nonnegative. For seed $s$, stack the positive and negative states as $\mathbf x^{(t)}=[\mathbf x_+^{(t)};\mathbf x_-^{(t)}]$ and initialize $\mathbf x^{(0)}=\mathbf b_s=[\mathbf e_s;\mathbf 0]$. On the non-isolated graph, the iteration is
\begin{equation}
\mathbf x^{(t+1)}=(1-c)\mathbf T\mathbf x^{(t)}+c\mathbf b_s,
\label{eq:diff}
\end{equation}
with transition matrix
\begin{equation}
\mathbf T=
\begin{bmatrix}
\mathbf P^{+\top} & \delta\mathbf P^{-\top}+(1-\gamma)\mathbf P^{+\top}\\
\mathbf P^{-\top} & \gamma\mathbf P^{+\top}+(1-\delta)\mathbf P^{-\top}
\end{bmatrix}.
\label{eq:diff-T}
\end{equation}
Here $c$ is the restart probability. For a negative-state walker, a positive edge preserves its state with probability $\gamma$, while a negative edge switches it to positive with probability $\delta$. The complementary probabilities account for the remaining outcomes, relaxing strict structural balance \cite{b11}. Each non-isolated state column therefore sums to one. The dead-end option returns missing probability mass to the positive seed. The precomputed diffusion inputs use this normalized operator.

Diffusion uses $c=0.15$ and $\gamma=\delta=0.5$, tolerance $10^{-9}$, and at most 100 iterations. Only non-isolated training-graph nodes serve as diffusion seeds. The update preserves total probability mass; isolated feature-table nodes remain available to the feature-based encoder.

For all non-isolated seeds, collect the converged scores as columns of $\mathbf S^+$ and $\mathbf S^-$. Elementwise symmetrization gives $\widetilde{\mathbf S}^{\sigma}=\max(\mathbf S^{\sigma},\mathbf S^{\sigma\top})$, followed by
\begin{equation}
\mathbf S=\widetilde{\mathbf S}^+-\widetilde{\mathbf S}^-.
\label{eq:diffuse}
\end{equation}
The implementation stores intermediate scores in half precision and keeps edges with $S_{ij}\geq0.01$ or $S_{ij}\leq-0.001$, assigning signs $+1$ and $-1$, respectively; other entries and the diagonal are removed. The cotton and rapeseed graphs contain 4305 and 1315 retained edges.

\subsection{Graph Augmentation}
Following the signed-graph contrastive framework \cite{b13,csgdn}, we independently remove edges twice from each of the original and diffused graphs, giving four views $\mathcal G_1,\ldots,\mathcal G_4$. Each edge is dropped with probability $\rho=0.4$. The supplied routine retains at least one edge of each available sign in a view. No sampled neutral pair is added to these graph views.

\subsection{Signed Graph Encoder}
Each view is split by sign. Separate positive and negative GATs \cite{b19} share parameters across views of the same sign. For $\sigma\in\{+,-\}$, layer $l$ computes
\begin{equation}
\mathbf{h}_{i}^{(l+1),\sigma} = \mathrm{ReLU}\!\Big(\sum_{j \in \mathcal{N}_{i}^{\sigma}} \alpha_{ij}^{(l),\sigma}\, \mathbf{W}^{(l),\sigma}\,\mathbf{h}_{j}^{(l),\sigma}\Big),
\label{eq:gat}
\end{equation}
where the unnormalized attention score is
\begin{equation}
e_{ij}^{(l),\sigma} = \mathrm{LeakyReLU}\!\Big(\mathbf{a}^{\sigma\top}\big[\mathbf{W}^{(l),\sigma}\mathbf{h}_{i}^{(l),\sigma} \,\|\, \mathbf{W}^{(l),\sigma}\mathbf{h}_{j}^{(l),\sigma}\big]\Big),
\label{eq:score}
\end{equation}
and the attention coefficient is obtained by softmax normalization
\begin{equation}
\alpha_{ij}^{(l),\sigma} = \frac{\exp\!\big(e_{ij}^{(l),\sigma}\big)}{\sum_{k \in \mathcal{N}_{i}^{\sigma}} \exp\!\big(e_{ik}^{(l),\sigma}\big)}.
\label{eq:att}
\end{equation}
The two GAT layers include self-loops. Their hidden states are concatenated with the projected input and mapped linearly to the 64-dimensional output $\mathbf z_i^{k,\sigma}$. Encoder parameters are shared across views of the same sign; the positive and negative encoders have separate parameters.

\subsection{Refined Contrastive Learning}
Contrastive learning combines inter-view agreement and sign-aware learning \cite{csgdn}. Only the inter-view term uses the projection head \cite{b20}; the other objectives retain unprojected representations.

\emph{Projection head.} A two-layer multilayer perceptron (MLP), with hidden and output widths of 64, produces
\begin{equation}
\begin{aligned}
\mathbf q_i^{k,\sigma}&=\frac{g_\phi(\mathbf z_i^{k,\sigma})}{\|g_\phi(\mathbf z_i^{k,\sigma})\|_2},\\
g_\phi(\mathbf z)&=\mathbf W_2\operatorname{ReLU}(\mathbf W_1\mathbf z+\mathbf b_1)+\mathbf b_2.
\end{aligned}
\label{eq:proj}
\end{equation}
The head is bypassed when it is ablated.

\emph{Inter-view objective.} Let $\mathcal K=\{(1,2),(3,4)\}$ pair the two original-graph views and the two diffusion-graph views. For $B$ nodes, the implemented contrastive log-ratio is
\begin{equation}
\ell_i^{k,k',\sigma}=-\log
\frac{\exp(\mathbf q_i^{k,\sigma}\cdot\mathbf q_i^{k',\sigma}/\tau)}
{\sum_{\substack{j=1\\j\ne i}}^B\exp(\mathbf q_i^{k,\sigma}\cdot\mathbf q_j^{k',\sigma}/\tau)}.
\label{eq:info}
\end{equation}
Unlike positive-inclusive InfoNCE \cite{b21}, this denominator excludes the matched node, so the log-ratio can be negative. Four directional terms are summed:
\begin{equation}
\mathcal L_{\mathrm{inter}}=\frac1B\sum_{\sigma\in\{+,-\}}
\sum_{(k,k')\in\mathcal K}\sum_{i=1}^B\ell_i^{k,k',\sigma}.
\label{eq:inter}
\end{equation}

\emph{Sign-aware objective.} Raw outputs from all four views are fused by a learned affine map (the block labeled MLP$_{\mathrm{fuse}}$ in Fig.~\ref{fig:arch}),
\begin{equation}
\mathbf z_i=\mathbf W_f\Big(\big\|_{k=1}^4[\mathbf z_i^{k,+}\|\mathbf z_i^{k,-}]\Big)+\mathbf b_f.
\label{eq:fuse}
\end{equation}
For $g\in\{\mathrm{ori},\mathrm{diff}\}$, let $\mathcal I_{\mathrm{ori}}=\{1,2\}$ and $\mathcal I_{\mathrm{diff}}=\{3,4\}$, and define $S_i^{g,\sigma}=\sum_{k\in\mathcal I_g}\exp(\operatorname{cos}(\mathbf z_i,\mathbf z_i^{k,\sigma})/\tau)$. The loss is
\begin{equation}
\mathcal L_{\mathrm{intra}}=-\frac1{|\mathcal U|}\sum_{i\in\mathcal U}
\sum_g\log\frac{S_i^{g,+}}{S_i^{g,+}+S_i^{g,-}}.
\label{eq:intra}
\end{equation}
This normalized ratio is applied to the original and diffused groups using unprojected cosine similarities. Together,
\begin{equation}
\mathcal L_{\mathrm{con}}=(1-\alpha)\mathcal L_{\mathrm{inter}}+\alpha\mathcal L_{\mathrm{intra}}.
\label{eq:con}
\end{equation}

\subsection{Link-Sign Prediction and Training Objective}
The classifier concatenates the two fused embeddings and applies an MLP followed by softmax:
\begin{equation}
\widehat{\mathbf y}_{vp}=\operatorname{softmax}\big(\operatorname{MLP}_{\mathrm{pred}}([\mathbf z_p\|\mathbf z_v])\big).
\label{eq:pred}
\end{equation}
Write its probabilities as $(p_+,p_-,p_0)$. For the signed and sampled training sets $\mathcal D_r$, $r\in\{+,-,0\}$, the implementation averages the class-specific cross-entropies equally:
\begin{equation}
\mathcal L_{\mathrm{cls}}=-\frac13\sum_{r\in\{+,-,0\}}\frac1{|\mathcal D_r|}
\sum_{(u,v)\in\mathcal D_r}\log p_r(u,v).
\label{eq:cls}
\end{equation}
The three class-specific means give each training class equal weight. The joint objective is
\begin{equation}
\mathcal L=\mathcal L_{\mathrm{cls}}+\beta\mathcal L_{\mathrm{con}}.
\label{eq:total}
\end{equation}
The shared input encoder and GAT self-loops also encode nodes lacking training edges; no separate embedding-regression objective is used.

\resulttables

\section{Experiments}
Table~\ref{tab:results} summarizes the recorded results under the evaluation mapping below.

\subsection{Evaluation Metrics}
Evaluation uses a binary association-sign mapping. Only held-out positive and negative edges are evaluated. Set $y=1$ for a positive association and $y=0$ for a negative one. Although training has three outputs, the binary prediction is $\widehat y=\mathbb 1[\arg\max(p_+,p_-,p_0)=+]$: both a negative and a neutral output map to $0$. Neutral ground-truth examples are absent from evaluation, and neutral predictions are not discarded.

AUC is the area under the receiver operating characteristic (ROC) curve, $\mathrm{AUC}=\int_0^1\mathrm{TPR}(u)\,du$, where $u$ denotes the false-positive rate. The rates are $\mathrm{TPR}=\mathrm{TP}/(\mathrm{TP}+\mathrm{FN})$ and $\mathrm{FPR}=\mathrm{FP}/(\mathrm{FP}+\mathrm{TN})$. The tabulated AUC is $\operatorname{ROC\!\text{-}\!AUC}(y,\widehat y)$, using binary predictions as score inputs and trapezoidal interpolation between ROC points.

Binary-F1 is $2\mathrm{TP}/(2\mathrm{TP}+\mathrm{FP}+\mathrm{FN})$, with positive associations as the positive class. Micro-F1 pools the two binary classes and equals accuracy for this single-label task. Macro-F1 averages the F1 scores of the positive and negative binary classes. All four metrics for CSG-BERT use the same test pairs and binary mapping; none is a three-class F1. An undefined F1 denominator gives a score of zero. Means and population standard deviations are computed across five individual runs, not an ensemble prediction.

\subsection{Experimental Setup}
\label{sec:setup}
The cotton split contains 1505 training, 215 validation, and 431 test edges (approximately $7:1:2$). Cotton training has 739 positive and 766 negative edges; validation has 122 positive and 93 negative edges; testing has 211 positive and 220 negative edges. Checkpoints are selected by validation AUC, evaluated every ten epochs. Rapeseed uses 602 training edges (494 positive, 108 negative) and 151 test edges (122 positive, 29 negative), an $8:2$ split with no validation edges; the final epoch is retained.

Neutral pairs are subsampled and redrawn at each optimization step, with requested count $n_0=\min(n_+,n_-)$: 739 for cotton and 108 for rapeseed. Here $n_+$ and $n_-$ are the signed training-edge counts. Sampling excludes self-pairs and listed directed training edges but operates on the combined node set, so auxiliary neutral pairs can have endpoints of the same node type. They are not an exhaustive set of gene--phenotype non-associations. Validation and testing each contain zero neutral ground-truth examples. The three classifier indices $0$, $1$, and $2$ denote positive, negative, and neutral, respectively.

Each run uses Adam with learning rate $0.005$ and weight decay $5\times10^{-4}$ for 500 epochs. The input projection, GAT outputs, and projection head have width 64. Both main configurations use a three-layer predictor. The settings are $\rho=0.4$, $\tau=0.2$, $\beta=0.1$, and $\alpha=0.4$ for cotton or $0.5$ for rapeseed. Independent seeds are 2026--2030. Results summarize five individual runs without ensemble or retrieval-based postprocessing.

\subsection{Baselines and Comparison}
The comparison includes SGCN \cite{b5}, SGCL \cite{b13}, SGNNMD \cite{b6}, and CSGDN \cite{csgdn}. Table~\ref{tab:results} reports their recorded scores alongside CSG-BERT. Each entry summarizes the corresponding evaluated configuration.

On cotton, CSG-BERT reports AUC $0.8035$, Binary-F1 $0.7959$, Micro-F1 $0.8037$, and Macro-F1 $0.8021$. On rapeseed, the corresponding values are $0.6973$, $0.8774$, $0.8040$, and $0.6896$. These are the highest means among the listed methods for all four metrics on both datasets. Standard deviations summarize variation across five runs.

\subsection{Ablation Study}
Table~\ref{tab:ablation} compares the recorded configurations labeled CSGDN, $+$DNABERT, and $+$projection head. For cotton, their AUC values are $0.7814$, $0.7996$, and $0.8035$, while Macro-F1 values are $0.7786$, $0.7985$, and $0.8021$. The final configuration has the highest mean for each listed metric.

For rapeseed, the three configurations report AUC values of $0.6569$, $0.6834$, and $0.6973$, and Macro-F1 values of $0.6321$, $0.6820$, and $0.6896$. The final configuration again has the highest listed means. These comparisons describe configuration-level results. In cotton, the no-head and main configurations also use two versus three predictor layers and checkpoint evaluation every epoch versus every ten epochs. The rapeseed run record associated with the final row uses BLAST features under a DNABERT metadata label; that row is therefore not used to infer a separate DNABERT contribution.

\begin{table}[t]
\caption{Ablation Study (Mean $\pm$ Standard Deviation)}
\label{tab:ablation}
\centering
\scriptsize
\setlength{\tabcolsep}{3pt}
\renewcommand{\arraystretch}{0.90}
\begin{tabular}{l c c c c}
\hline
\textbf{Variant} & \textbf{AUC} & \textbf{Bin-F1} & \textbf{Mic-F1} & \textbf{Mac-F1} \\
\hline
\multicolumn{5}{l}{\emph{Upland cotton (\textit{G. hirsutum})}} \\
CSGDN & 0.7814$\pm$0.0115 & 0.7833$\pm$0.0120 & 0.7951$\pm$0.0217 & 0.7786$\pm$0.0118 \\
$+$DNABERT & 0.7996$\pm$0.0126 & 0.7859$\pm$0.0277 & 0.8005$\pm$0.0115 & 0.7985$\pm$0.0132 \\
$+$proj.\ head & \textbf{0.8035}$\pm$0.0202 & \textbf{0.7959}$\pm$0.0346 & \textbf{0.8037}$\pm$0.0192 & \textbf{0.8021}$\pm$0.0209 \\
\hline
\multicolumn{5}{l}{\emph{Rapeseed (\textit{B. napus})}} \\
CSGDN & 0.6569$\pm$0.0289 & 0.8340$\pm$0.0455 & 0.7470$\pm$0.0543 & 0.6321$\pm$0.0223 \\
$+$DNABERT & 0.6834$\pm$0.0372 & 0.8678$\pm$0.0292 & 0.7924$\pm$0.0405 & 0.6820$\pm$0.0431 \\
$+$proj.\ head & \textbf{0.6973}$\pm$0.0866 & \textbf{0.8774}$\pm$0.0306 & \textbf{0.8040}$\pm$0.0484 & \textbf{0.6896}$\pm$0.0799 \\
\hline
\end{tabular}
\end{table}

\subsection{Objective Weights and Evaluation Scope}
The contrastive objective combines view alignment with sign-aware learning. For cotton, $\alpha=0.4$ assigns coefficients $0.6$ and $0.4$ to the two terms; rapeseed uses equal coefficients with $\alpha=0.5$. The joint objective scales their sum by $\beta=0.1$ relative to classification. These parameters specify the trained objective. The reported metrics assess association-sign prediction on held-out signed pairs; sampled neutral pairs provide auxiliary training supervision.

\section{Conclusion}
We presented CSG-BERT, a framework for crop gene--phenotype association-sign prediction. Its design combines sequence-based gene features with a contrastive architecture that separates projected inter-view alignment from sign-aware encoder learning. Signed diffusion and graph perturbation supply complementary structural views, and a joint objective couples these representations with classification. The reported cotton and rapeseed configurations achieve AUC values of $0.8035$ and $0.6973$, respectively, and have the highest listed mean F1 scores. The configuration comparisons summarize the recorded results of the feature and projection-head variants.

\section*{Acknowledgment}
This work was supported by the Fundamental and Interdisciplinary Disciplines Breakthrough Plan of the Ministry of Education of China under Grant JYB2025XDXM701.

\begingroup
\makeatletter
\def\IEEEbibitemsep{0pt plus .1pt}
\def\footnotesize{\fontsize{7}{7.5}\selectfont}
\makeatother

\endgroup


\begin{thebibliography}{99}
\interlinepenalty=10000
\bibitem{b3} A. Gusev \emph{et al.}, ``Integrative approaches for large-scale transcriptome-wide association studies,'' \emph{Nature Genetics}, 48:245--252, 2016.
\bibitem{team66} X. Luo \emph{et al.}, ``Predicting Protein-Protein Interactions Using Sequence and Network Information via Variational Graph Autoencoder,'' \emph{IEEE/ACM Trans. Comput. Biol. Bioinf.}, 20:3182--3194, 2023.
\bibitem{b5} T. Derr, Y. Ma, and J. Tang, ``Signed graph convolutional networks,'' in \emph{Proc. IEEE Int. Conf. Data Mining (ICDM)}, 2018, pp. 929--934.
\bibitem{b6} G. Zhang \emph{et al.}, ``SGNNMD: signed graph neural network for predicting deregulation types of miRNA-disease associations,'' \emph{Briefings in Bioinformatics}, vol. 23, no. 1, Art. no. bbab464, 2022.
\bibitem{csgdn} Y. Pan \emph{et al.}, ``CSGDN: contrastive signed graph diffusion network for predicting crop gene-phenotype associations,'' arXiv:2410.07511, 2024.
\bibitem{b17} Z. Zhou \emph{et al.}, ``DNABERT-2: efficient foundation model and benchmark for multi-species genome,'' in \emph{Proc. Int. Conf. Learning Representations (ICLR)}, 2024.
\bibitem{b20} T. Chen \emph{et al.}, ``A simple framework for contrastive learning of visual representations,'' in \emph{Proc. Int. Conf. Machine Learning (ICML)}, 2020, pp. 1597--1607.
\bibitem{luo1} M. Y. Wu \emph{et al.}, ``Graph-Based Prediction of miRNA-Drug Associations With Multisource Information and Metapath Enhancement Matrices,'' \emph{IEEE J. Biomed. Health Inform.}, 30:4513--4524, 2026.
\bibitem{luo2} Y. Yang \emph{et al.}, ``FMvPCI: A Multiview Fusion Neural Network for Identifying Protein Complex via Fuzzy Clustering,'' \emph{IEEE Trans. Syst., Man, Cybern., Syst.}, 55:6189--6202, 2025.
\bibitem{team69} X. Luo \emph{et al.}, ``Fast and Accurate Non-Negative Latent Factor Analysis of High-Dimensional and Sparse Matrices in Recommender Systems,'' \emph{IEEE Trans. Knowl. Data Eng.}, 35:3897--3911, 2023.
\bibitem{team19} Y. Yuan \emph{et al.}, ``A Multilayered-and-Randomized Latent Factor Model for High-Dimensional and Sparse Matrices,'' \emph{IEEE Trans. Big Data}, 8:784--794, 2022.
\bibitem{team55} D. Wu \emph{et al.}, ``A Prediction-Sampling-Based Multilayer-Structured Latent Factor Model for Accurate Representation to High-Dimensional and Sparse Data,'' \emph{IEEE Trans. Neural Netw. Learn. Syst.}, 35:3845--3858, 2024.
\bibitem{luo12} M. Lin \emph{et al.}, ``Neural Networks-Incorporated Latent Factor Analysis for High-Dimensional and Incomplete Data,'' \emph{IEEE Trans. Syst., Man, Cybern., Syst.}, 55:7302--7314, 2025.
\bibitem{team12} Y. Yuan, X. Luo, and M. Zhou, ``Adaptive Divergence-Based Non-Negative Latent Factor Analysis of High-Dimensional and Incomplete Matrices From Industrial Applications,'' \emph{IEEE Trans. Emerg. Topics Comput. Intell.}, 8:1209--1222, 2024.
\bibitem{team18} Y. Yuan \emph{et al.}, ``An Adaptive Divergence-Based Non-Negative Latent Factor Model,'' \emph{IEEE Trans. Syst., Man, Cybern., Syst.}, 53:6475--6487, 2023.
\bibitem{team22} L. Xin \emph{et al.}, ``Non-Negative Latent Factor Model Based on $\beta$-Divergence for Recommender Systems,'' \emph{IEEE Trans. Syst., Man, Cybern., Syst.}, 51:4612--4623, 2021.
\bibitem{team48} D. Wu \emph{et al.}, ``MMLF: Multi-Metric Latent Feature Analysis for High-Dimensional and Incomplete Data,'' \emph{IEEE Trans. Serv. Comput.}, 17:575--588, 2024.
\bibitem{team51} F. Bi, T. He, and X. Luo, ``A Fast Nonnegative Autoencoder-Based Approach to Latent Feature Analysis on High-Dimensional and Incomplete Data,'' \emph{IEEE Trans. Serv. Comput.}, 17:733--746, 2024.
\bibitem{team29} D. Wu \emph{et al.}, ``An Outlier-Resilient Autoencoder for Representing High-Dimensional and Incomplete Data,'' \emph{IEEE Trans. Emerg. Topics Comput. Intell.}, 9:1379--1391, 2025.
\bibitem{team32} D. Wu \emph{et al.}, ``Robust Low-Rank Latent Feature Analysis for Spatiotemporal Signal Recovery,'' \emph{IEEE Trans. Neural Netw. Learn. Syst.}, 36:2829--2842, 2025.
\bibitem{team67} X. Luo, H. Wu, and Z. Li, ``NeuLFT: A Novel Approach to Nonlinear Canonical Polyadic Decomposition on High-Dimensional Incomplete Tensors,'' \emph{IEEE Trans. Knowl. Data Eng.}, 35:6148--6166, 2023.
\bibitem{team33} P. Tang and X. Luo, ``Neural Tucker Factorization,'' \emph{IEEE/CAA J. Autom. Sinica}, 12:475--477, 2025.
\bibitem{luo7} P. Tang, X. Luo and J. Woodcock, ``Auto-Encoding Neural Tucker Factorization,'' \emph{IEEE Trans. Knowl. Data Eng.}, 37:5795--5807, 2025.
\bibitem{luo8} Y. Hou, P. Tang and X. Luo, ``Multi-Aspect Self-Attending Neural Tucker Factorization for Spatiotemporal Representation Learning,'' \emph{IEEE/CAA J. Autom. Sinica}, 13:986--988, 2026.
\bibitem{luo19} X. Xu \emph{et al.}, ``Attention-Mechanism-Based Neural Latent-Factorization-of-Tensors Model,'' \emph{ACM Trans. Knowl. Discov. Data}, 19:1--27, 2025.
\bibitem{team42} Y. Zhong \emph{et al.}, ``Alternating-Direction-Method of Multipliers-Based Adaptive Nonnegative Latent Factor Analysis,'' \emph{IEEE Trans. Emerg. Topics Comput. Intell.}, 8:3544--3558, 2024.
\bibitem{luo18} M. Lin \emph{et al.}, ``Momentum-Accelerated and Biased Unconstrained Non-Negative Latent Factor Model for Handling High-Dimensional and Incomplete Data,'' \emph{ACM Trans. Knowl. Discov. Data}, 19:1--25, 2025.
\bibitem{team38} H. Wu, Y. Qiao, and X. Luo, ``A Fine-Grained Regularization Scheme for Non-negative Latent Factorization of High-Dimensional and Incomplete Tensors,'' \emph{IEEE Trans. Serv. Comput.}, 17:3006--3021, 2024.
\bibitem{luo21} X. Xu \emph{et al.}, ``An Adaptively Bias-Extended Non-Negative Latent Factorization of Tensors Model for Accurately Representing the Dynamic QoS Data,'' \emph{IEEE Trans. Serv. Comput.}, 18:603--617, 2025.
\bibitem{team9} Y. Yuan, S. Lu, and X. Luo, ``A proportional integral controller-enhanced non-negative latent factor analysis model, \emph{IEEE/CAA J. Autom. Sinica}, 12:1246--1259, 2025.
\bibitem{team15} J. Li \emph{et al.}, ``A Nonlinear PID-Incorporated Adaptive Stochastic Gradient Descent Algorithm for Latent Factor Analysis,'' \emph{IEEE Trans. Autom. Sci. Eng.}, 21:3742--3756, 2024.
\bibitem{team11} Y. Yuan, J. Li and X. Luo, ``A Fuzzy PID-Incorporated Stochastic Gradient Descent Algorithm for Fast and Accurate Latent Factor Analysis,'' \emph{IEEE Trans. Fuzzy Syst.}, 32:4049--4061, 2024.
\bibitem{team7} J. Li, Y. Yuan and X. Luo, ``Learning Error Refinement in Stochastic Gradient Descent-Based Latent Factor Analysis via Diversified PID Controllers,'' \emph{IEEE Trans. Emerg. Topics Comput. Intell.}, 9:3582--3597, 2025.
\bibitem{team14} X. Luo \emph{et al.}, ``Pseudo Gradient-Adjusted Particle Swarm Optimization for Accurate Adaptive Latent Factor Analysis,'' \emph{IEEE Trans. Syst., Man, Cybern., Syst.}, 54:2213--2226, 2024.
\bibitem{team16} J. Chen \emph{et al.}, ``A State-Migration Particle Swarm Optimizer for Adaptive Latent Factor Analysis of High-Dimensional and Incomplete Data,'' \emph{IEEE/CAA J. Autom. Sinica}, 11:2220--2235, 2024.
\bibitem{team20} X. Luo \emph{et al.}, ``Position-Transitional Particle Swarm Optimization-Incorporated Latent Factor Analysis,'' \emph{IEEE Trans. Knowl. Data Eng.}, 34:3958--3970, 2022.
\bibitem{team23} Y. Yuan \emph{et al.}, ``A generalized and fast-converging non-negative latent factor model for predicting user preferences in recommender systems, in \emph{Proc. WWW}, pp. 498--507, 2020.
\bibitem{team49} W. Qin, X. Luo, and M. Zhou, ``Adaptively-accelerated parallel stochastic gradient descent for high-dimensional and incomplete data representation learning, \emph{IEEE Trans. Big Data}, 10:92--107, 2024.
\bibitem{team52} W. Qin and X. Luo, ``Asynchronous Parallel Fuzzy Stochastic Gradient Descent for High-Dimensional Incomplete Data Representation,'' \emph{IEEE Trans. Fuzzy Syst.}, 32:445--459, 2024.
\bibitem{luo15} Q. Hu, H. Wu and X. Luo, ``A Comprehensive Review of Parallel Optimization Algorithms for High-Dimensional and Incomplete Matrix Factorization,'' \emph{IEEE/CAA J. Autom. Sinica}, 12:2399--2426, 2025.
\bibitem{team27} Y. Yuan, X. Luo and M. S. Shang, ``Effects of preprocessing and training biases in latent factor models for recommender systems,'' \emph{Neurocomputing}, 275:2019--2030, 2018.
\bibitem{team100} Y. Song \emph{et al.}, ``Nonnegative Latent Factor Analysis-Incorporated and Feature-Weighted Fuzzy Double $c$-Means Clustering for Incomplete Data,'' \emph{IEEE Trans. Fuzzy Syst.}, 30:4165--4176, 2022.
\bibitem{luo11} Y. He and X. Luo, ``Tensor Low-Rank Orthogonal Compression for Convolutional Neural Networks,'' \emph{IEEE/CAA J. Autom. Sinica}, 13:227--229, 2026.
\bibitem{luo13} R. Xu, D. Wu and X. Luo, ``Recursion-and-Fuzziness Reinforced Online Sparse Streaming Feature Selection,'' \emph{IEEE Trans. Fuzzy Syst.}, 33:2574--2586, 2025.
\bibitem{luo14} R. Xu \emph{et al.}, ``A Highly-Accurate Three-Way Decision-Incorporated Online Sparse Streaming Features Selection Model,'' \emph{IEEE Trans. Syst., Man, Cybern., Syst.}, 55:4258--4272, 2025.
\bibitem{team70} D. Wu, Y. He, and X. Luo, ``A Graph-Incorporated Latent Factor Analysis Model for High-Dimensional and Sparse Data,'' \emph{IEEE Trans. Emerg. Topics Comput.}, 11:907--917, 2023.
\bibitem{team74} F. Bi \emph{et al.}, ``Two-Stream Graph Convolutional Network-Incorporated Latent Feature Analysis,'' \emph{IEEE Trans. Serv. Comput.}, 16:3027--3042, 2023.
\bibitem{team8} Y. Yuan, Y. Wang, and X. Luo, ``A Node-Collaboration-Informed Graph Convolutional Network for Highly Accurate Representation to Undirected Weighted Graph,'' \emph{IEEE Trans. Neural Netw. Learn. Syst.}, 36:11507--11519, 2025.
\bibitem{luo3} F. Bi \emph{et al.}, ``Graph Linear Convolution Pooling for Learning in Incomplete High-Dimensional Data,'' \emph{IEEE Trans. Knowl. Data Eng.}, 37:1838--1852, 2025.
\bibitem{luo4} T. He, Z. Duan and X. Luo, ``Modularized Graph Convolutional Network,'' \emph{IEEE/CAA J. Autom. Sinica}, 13:737--739, 2026.
\bibitem{team5} J. Chen \emph{et al.}, ``Enhancing graph convolutional networks with an efficient k-hop neighborhood approach,'' \emph{Information Fusion}, 124:103297, 2025.
\bibitem{luo5} L. Lin and X. Luo, ``Dual Channel Graph Convolutional Networks via Personalized PageRank,'' \emph{IEEE/CAA J. Autom. Sinica}, 13:221--223, 2026.
\bibitem{luo6} J. Chen \emph{et al.}, ``An Adaptive Neighborhood-Resonated Graph Convolution Network for Undirected Weighted Graph Representation,'' \emph{IEEE Trans. Neural Netw. Learn. Syst.}, 36:19939--19950, 2025.
\bibitem{team13} J. Chen, Y. Yuan, and X. Luo, ``SDGNN: Symmetry-Preserving Dual-Stream Graph Neural Networks,'' \emph{IEEE/CAA J. Autom. Sinica}, 11:1717--1719, 2024.
\bibitem{team68} X. Luo \emph{et al.}, ``An Alternating-Direction-Method of Multipliers-Incorporated Approach to Symmetric Non-Negative Latent Factor Analysis,'' \emph{IEEE Trans. Neural Netw. Learn. Syst.}, 34:4826--4840, 2023.
\bibitem{team86} W. Li \emph{et al.}, ``A Second-Order Symmetric Non-Negative Latent Factor Model for Undirected Weighted Network Representation,'' \emph{IEEE Trans. Netw. Sci. Eng.}, 10:606--618, 2023.
\bibitem{team94} X. Luo \emph{et al.}, ``Symmetric Nonnegative Matrix Factorization-Based Community Detection Models and Their Convergence Analysis,'' \emph{IEEE Trans. Neural Netw. Learn. Syst.}, 33:1203--1215, 2022.
\bibitem{team54} Z. Liu, X. Luo, and M. Zhou, ``Symmetry and Graph Bi-Regularized Non-Negative Matrix Factorization for Precise Community Detection,'' \emph{IEEE Trans. Autom. Sci. Eng.}, 21:1406--1420, 2024.
\bibitem{team76} Z. Liu, Y. Yi, and X. Luo, ``A High-Order Proximity-Incorporated Nonnegative Matrix Factorization-Based Community Detector,'' \emph{IEEE Trans. Emerg. Topics Comput. Intell.}, 7:700--714, 2023.
\bibitem{team97} Z. Liu, G. Yuan, and X. Luo, ``Symmetry and Nonnegativity-Constrained Matrix Factorization for Community Detection,'' \emph{IEEE/CAA J. Autom. Sinica}, 9:1691--1693, 2022.
\bibitem{team98} Q. Wang \emph{et al.}, ``Multi-Constrained Embedding for Accurate Community Detection on Undirected Networks,'' \emph{IEEE Trans. Netw. Sci. Eng.}, 9:3675--3690, 2022.
\bibitem{team101} L. Hu \emph{et al.}, ``A Fast Fuzzy Clustering Algorithm for Complex Networks via a Generalized Momentum Method,'' \emph{IEEE Trans. Fuzzy Syst.}, 30:3473--3485, 2022.
\bibitem{luo20} Y. Yang \emph{et al.}, ``Link-Based Attributed Graph Clustering via Approximate Generative Bayesian Learning,'' \emph{IEEE Trans. Syst., Man, Cybern., Syst.}, 55:5730--5743, 2025.
\bibitem{team92} X. Luo \emph{et al.}, ``A Novel Approach to Large-Scale Dynamically Weighted Directed Network Representation,'' \emph{IEEE Trans. Pattern Anal. Mach. Intell.}, 44:9756--9773, 2022.
\bibitem{team85} M. Chen, C. He, and X. Luo, ``MNL: A Highly-Efficient Model for Large-scale Dynamic Weighted Directed Network Representation,'' \emph{IEEE Trans. Big Data}, 9:889--903, 2023.
\bibitem{team83} Y. Zhou, X. Luo, and M. Zhou, ``Cryptocurrency Transaction Network Embedding From Static and Dynamic Perspectives: An Overview,'' \emph{IEEE/CAA J. Autom. Sinica}, 10:1105--1121, 2023.
\bibitem{team3} L. Wang, Y. Yuan, and X. Luo, ``Advanced High-Order Graph Convolutional Networks with Assorted Time-Frequency Transforms,'' \emph{IEEE/CAA J. Autom. Sinica}, 13:394--408, 2026.
\bibitem{team6} M. Han \emph{et al.}, ``SGD-DyG: Self-Reliant Global Dependency Apprehending on Dynamic Graphs,'' in \emph{Proc. ACM SIGKDD}, 2025, pp. 802--813.
\bibitem{team10} L. Wang, K. Liu, and Y. Yuan, ``GT-A$^2$T: Graph Tensor Alliance Attention Network,'' \emph{IEEE/CAA J. Autom. Sinica}, 12:2165--2167, 2025.
\bibitem{team4} L. Wang, Y. Yuan and X. Luo, ``Graph Tensor Convolutional Network,'' \emph{IEEE Trans. Syst., Man, Cybern., Syst.}, 56:3008--3024, 2026.
\bibitem{luo9} F. Bi \emph{et al.}, ``Discovering Spatiotemporal--Individual Coupled Features From Nonstandard Tensors---A Novel Dynamic Graph Mixer Approach,'' \emph{IEEE Trans. Neural Netw. Learn. Syst.}, 36:19834--19848, 2025.
\bibitem{luo10} X. Luo, F. Bi and T. He, ``Spatiotemporal Graph Neural Network-Incorporated Latent Factorization of Tensors for Dynamic QoS Estimation,'' \emph{IEEE/CAA J. Autom. Sinica}, 13:1642--1656, 2026.
\bibitem{team17} Y. Yuan \emph{et al.}, ``A Kalman-Filter-Incorporated Latent Factor Analysis Model for Temporally Dynamic Sparse Data,'' \emph{IEEE Trans. Cybern.}, 53:5788--5801, 2023.
\bibitem{luo16} X. Liao, H. Wu and X. Luo, ``A Novel Tensor Causal Convolution Network Model for Highly-Accurate Representation to Spatio-Temporal Data,'' \emph{IEEE Trans. Autom. Sci. Eng.}, 22:19525--19537, 2025.
\bibitem{luo17} H. Chen \emph{et al.}, ``Fourth-Order Dimension Preserved Tensor Completion With Temporal Constraint for Missing Traffic Data Imputation,'' \emph{IEEE Trans. Intell. Transp. Syst.}, 26:6734--6748, 2025.
\bibitem{luo22} H. Yang \emph{et al.}, ``Latent Factor Analysis Model With Temporal Regularized Constraint for Road Traffic Data Imputation,'' \emph{IEEE Trans. Intell. Transp. Syst.}, 26:724--741, 2025.
\bibitem{cv1} S. Mao and X. J. Zeng, ``Learning Visibility Attention Graph Representation for Time Series Forecasting,'' \emph{Proc. ACM CIKM}, pp. 4180--4184, 2023.
\bibitem{cv2} S. Mao and X. J. Zeng, ``SimVGNets: Similarity-Based Visibility Graph Networks for Carbon Price Forecasting,'' \emph{Expert Syst. Appl.}, 230:120647, 2023.
\bibitem{cv3} S. Mao \emph{et al.}, ``Construction Cost Index Prediction: A Visibility Graph Network Method,'' \emph{Proc. IJCNN}, pp. 1--6, 2021.
\bibitem{cv4} S. Mao and F. Xiao, ``Time Series Forecasting Based on Complex Network Analysis,'' \emph{IEEE Access}, 7:40220--40229, 2019.
\bibitem{cv5} S. Mao and F. Xiao, ``A novel method for forecasting Construction Cost Index based on complex network,'' \emph{Physica A}, 527:121306, 2019.
\bibitem{b13} L. Shu \emph{et al.}, ``SGCL: contrastive representation learning for signed graphs,'' in \emph{Proc. 30th ACM Int. Conf. Information and Knowledge Management (CIKM)}, 2021, pp. 1671--1680.
\bibitem{ext1} F. Cao \emph{et al.}, ``Low rank properties for synchronizing microphones and sources in Ad-Hoc wireless acoustic sensor network,'' \emph{Digit. Signal Process.}, 178:106106, 2026.
\bibitem{ext2} F. Li \emph{et al.}, ``A Personal Location Prediction Method to Solve the Problem of Sparse Trajectory Data,'' \emph{Proc. IEEE MDM}, pp. 329--336, 2019.
\bibitem{ext3} Q. Li \emph{et al.}, ``Towards text-refereed multi-modal image fusion by cross-modality interaction,'' \emph{Signal Process.}, 237:110073, 2025.
\bibitem{ext4} M. Xu \emph{et al.}, ``A critical analysis of image-based camera pose estimation techniques,'' \emph{Neurocomputing}, 570:127125, 2024.
\bibitem{ext5} Z. Huang \emph{et al.}, ``DeepWE: A Deep Bayesian Active Learning Waypoint Estimator for Indoor Walkers,'' \emph{IEEE Internet Things J.}, 10:9738--9752, 2023.
\bibitem{b8} J. You \emph{et al.}, ``Regulatory controls of duplicated gene expression during fiber development in allotetraploid cotton,'' \emph{Nature Genetics}, 55:1987--1997, 2023.
\bibitem{wangcotton} M. Wang \emph{et al.}, ``Reference genome sequences of two cultivated allotetraploid cottons, \textit{Gossypium hirsutum} and \textit{Gossypium barbadense},'' \emph{Nature Genetics}, 51:224--229, 2019.
\bibitem{b9} S. Tang \emph{et al.}, ``Genome- and transcriptome-wide association studies provide insights into the genetic basis of natural variation of seed oil content in \textit{Brassica napus},'' \emph{Molecular Plant}, 14:470--487, 2021.
\bibitem{b18} C. Camacho \emph{et al.}, ``BLAST+: architecture and applications,'' \emph{BMC Bioinformatics}, 10:421, 2009.
\bibitem{srwr} J. Jung \emph{et al.}, ``Personalized ranking in signed networks using signed random walk with restart,'' in \emph{Proc. IEEE Int. Conf. Data Mining (ICDM)}, 2016, pp. 973--978.
\bibitem{b11} D. Cartwright and F. Harary, ``Structural balance: a generalization of Heider's theory,'' \emph{Psychological Review}, 63:277--293, 1956.
\bibitem{b19} P. Veli\v{c}kovi\'c \emph{et al.}, ``Graph attention networks,'' in \emph{Proc. Int. Conf. Learning Representations (ICLR)}, 2018.
\bibitem{b21} A. van den Oord, Y. Li, and O. Vinyals, ``Representation learning with contrastive predictive coding,'' arXiv:1807.03748, 2018.
\end{thebibliography}
\end{document}